\documentclass[letterpaper]{article} 
\usepackage{aaai2027}  
\usepackage[hyphens]{url}  
\usepackage{graphicx} 
\usepackage{natbib}  
\usepackage{caption} 
\usepackage{algorithm}
\usepackage{algorithmic}

\usepackage{newfloat}
\usepackage{listings}
\DeclareCaptionStyle{ruled}{labelfont=normalfont,labelsep=colon,strut=off} 
\floatstyle{ruled}
\newfloat{listing}{tb}{lst}{}
\floatname{listing}{Listing}

\usepackage{booktabs}

\usepackage{color}
\usepackage[dvipsnames]{xcolor}

\usepackage{multirow}
\usepackage{amsmath}
\usepackage{multicol}
\usepackage{amssymb}
\usepackage{bm}

\title{From Supervision Scarcity to Scalable Practice: Structured LLM Feedback for Resistance-Aware Counselor Training (Extended Version)}
\author{
    Anqi Li\textsuperscript{\rm 1,2},
    Yuan Xie\textsuperscript{\rm 2}\corresponding,
    Zhenzhong Lan\textsuperscript{\rm 2}\corresponding
}
\affiliations{
    \textsuperscript{\rm 1}Zhejiang University, \textsuperscript{\rm 2}Westlake University\\

    \{lianqi, xieyuan, lanzhenzhong\}@westlake.edu.cn
}

\begin{document}

\maketitle

\begin{abstract}
Skillfully responding to client resistance is essential for psychotherapy, yet counselors rarely receive timely structured feedback because traditional supervision is scarce and costly.
We present an end-to-end pipeline that distills expert supervisory knowledge into an automated, locally deployable feedback system.
Through expert consensus with senior supervisors, we develop a five-module framework capturing the full supervisory chain, including interpreting resistance, anchoring strengths, pinpointing counter-therapeutic moves, revising principles, and modeling alternative responses. We construct \textsc{ResistanceFeedback}: 10,100 counselor responses to real resistance scenarios, with 5,010 expert-annotated ratings (Cohen's $\kappa = 0.76$) and dual-reviewed five-module feedback.
Fine-tuning an open-source 14B model with continual pre-training and multi-task learning yields 67.4\% accuracy and 61.7 macro-F1, outperforming the strongest few-shot proprietary baseline by over 10 points while producing higher-fidelity structured feedback validated by human experts.
In a randomized delayed post-test trial, counselors practicing with score-plus-structured feedback showed large gains in independent response quality on supervisor ratings ($d = 0.80$--$1.01$), whereas scores alone yielded no improvement.
Together, these results provide initial evidence that open-source LLMs can deliver structured, resistance-aware practice feedback that supports skill acquisition.

\end{abstract}

\begin{links}
    \link{Code}{https://github.com/AnqiLeee/ResistanceFeedback}
\end{links}

\section{Introduction}

\label{sec:intro}

\begin{table*}[]
\centering
\scalebox{0.75}{
\begin{tabular}{lcccccc}
\toprule
\textbf{Work}                            & \textbf{Focal Skill}              & \textbf{Feedback Form}              & \textbf{Resistance} & \textbf{Human Trial} & \textbf{Indp.} & \textbf{Follow-up} \\
\midrule
\citet{xiao2015rate}                      & Empathy                           & Scores                              & $\times$                   & $\times$                     &      $\times$           &        $\times$             \\
\citet{sharma2021partner}               & Empathy                           & Response rewriting                  & $\times$                    & RCT (assistive)      &       $\times$          &        $\times$             \\
\citet{chaszczewicz-etal-2024-multi} & Support strategies                & Multi-level feedback + Alternatives & $\times$                    & $\times$                     & $\times$               & $\times$                   \\
\citet{hsu2025care}                      & Helping microskills               & Alternative reply                   & $\times$                    & RCT (assistive)      & $\times$               & $\times$                   \\
\citet{louie2025upskill}               & Empathy / reflections / questions & Strengths + Alternative reply       & Partial†            & RCT(2-arm)           & $\times$               & $\times$                   \\
\citet{xu2026firstharmaisupervisor}         & Mistake correction                & Mistake ID + corrective FB          & $\times$                    & $\times$                     & $\times$               & $\times$                   \\
\textbf{This Work}                                & \textbf{Responses to resistance}           & \textbf{Score + 5-module FB}              & \pmb{$\checkmark$}                 & \textbf{RCT(3-arm)}           & \pmb{$\checkmark$}            & \pmb{$\checkmark$}       \\
\bottomrule
\end{tabular}}
\caption{Comparison with related AI systems for counseling trainee feedback and training.}
\label{tab:comparison}
\end{table*}

Client resistance, moments when a client denies, avoids, argues with, or ignores the therapeutic process, is among the most consequential phenomena in psychotherapy.
Unresolved resistance robustly predicts treatment failure and premature termination~\citep{beutler2002resistance,aviram2011resistance,button2015disentangling}.
Worse, counselors systematically mishandle these moments: the spontaneous ``righting reflex'' of teaching, confronting, and persuading escalates client noncompliance~\citep{patterson1985paradox,miller1993confrontation}. Even experienced therapists respond with counter-hostility~\citep{binder1997negative}, miss client-perceived alliance ruptures~\citep{hara2015awareness} and overestimate their own competence~\citep{walfish2012selfassessment}. These converging factors make external, behavior-specific feedback indispensable. 

Yet clinical supervision, the primary vehicle for such feedback, is resource-intensive, episodic, and inaccessible in most community settings. Without it, skills decay, and unsupervised practice consolidates errors~\citep{schwalbe2014sustaining,eubanks2018rupture}.
Deliberate-practice theory identifies what is absent: timely and informative feedback on concrete performance~\citep{anders2008deliberate,chow2015deliberate}.
Large language models (LLMs) appear well positioned to fill this gap, and recent work has explored automated assessment of empathy and treatment fidelity~\citep{xiao2015rate,perezrosas2017understanding,ahmadi2021review}, as well as rewriting counselor responses~\citep{sharma2021partner} or generating alternative replies~\citep{chaszczewicz-etal-2024-multi,hsu2025care}.

However, turning an LLM into a trustworthy supervisor for resistance episodes raises three challenges that prompting alone cannot overcome.
\textbf{(C1) Tacit expertise.}
What constitutes a good response to resistance and why, lives in the tacit judgment of senior supervisors. No operationalized resistance-specific framework exists that decomposes their reasoning into components a model can learn and a trainee can act on.
Existing AI feedback systems produce holistic scores or generic advice, whereas resistance demands case-specific reasoning that links a single counselor utterance to the client's momentary psychological function and to strategic alternatives.
\textbf{(C2) Supervision-grade data.}
No corpus pairs authentic resistance episodes with practitioner responses and expert supervisory feedback. Such data are costly because annotation demands senior clinical judgment, and naive coding of a subjective construct yields unreliable labels.
\textbf{(C3) Deployable competence.}
Clinical data governance typically forbids sending session content to third-party APIs, so the required competence must be instilled into an open-source model that institutions can host locally. Yet, as we show, even frontier proprietary models prompted with few-shot exemplars fall far short of expert agreement on this task.
Beyond these three, prior systems share a fourth, evaluative gap: they demonstrate that counselors perform better with AI assistance, but not that they learn (i.e., improve on subsequent independent performance after the tool is removed~\citep{hsu2025care}).

We address these challenges with an end-to-end pipeline, from expert knowledge elicitation to a controlled human trial, delivering automated, structured feedback on counselor responses to client resistance.
For \textbf{C1}, we conduct a three-stage expert consensus process~\citep{black1999consensus} with senior supervisors (15+ years of experience), yielding a five-module feedback framework that mirrors the full supervisory chain: (1)~interpreting the interactional meaning of the resistance, (2)~anchoring effective elements of the response, (3)~pinpointing counter-therapeutic statements, (4)~revising working principles, and (5)~modeling a concrete alternative response.
The framework is iteratively refined until independent application by the experts reaches high agreement, certifying that it is executable.
For \textbf{C2}, we construct \textsc{ResistanceFeedback}: 10,100 responses to real, de-identified resistance scenarios collected from 124 practicing counselors, of which 5,010 are annotated by five trained supervisors with an overall quality rating (Cohen's $\kappa = 0.76$) and complete five-module feedback produced under an iterative review protocol with a six-dimension quality rubric (Cohen's $\kappa = 0.82$).
For \textbf{C3}, we adapt an open-source 14B model via domain-adaptive continual pre-training on unlabeled counseling dialogue followed by multi-task supervised fine-tuning that jointly predicts ratings and generates structured feedback.
The resulting model attains 67.4\% accuracy and 61.7 macro-F1 on score prediction, surpassing the strongest few-shot proprietary baseline (GPT-5.2) by 10.1 and 14.1 points respectively. And its structured feedback is both lexically superior (+12.2 BLEU-4, +13.5 ROUGE-L) and rated higher by human experts.
Ablations show the two training objectives are complementary: feedback supervision regularizes minority-class scoring, and score supervision improves feedback fidelity.

Finally, we conduct a between-subjects, pre-/post-test proof-of-concept trial with practicing counselors randomly assigned to no-feedback, score-only, and full-feedback conditions.
Only the full-feedback group improved on subsequent independent responses, with large effects on blinded expert ratings across four clinical dimensions ($d=0.80$--$1.01$); scores alone produced no detectable change.
This dissociation localizes the training effect in the structured feedback content itself rather than in mere practice exposure or evaluative signal, and demonstrates skill acquisition rather than tool dependence.

Our contributions are fourfold:

(1) An expert-consensus, agreement-validated five-module feedback \textbf{framework} that operationalizes supervision for counselor responses to client resistance.

(2) A large-scale \textbf{corpus} of authentic resistance scenarios paired with practitioner responses, expert ratings, and quality-controlled structured feedback.

(3) An open-source, locally deployable \textbf{model} that jointly scores responses and generates structured feedback, outperforming frontier proprietary LLMs.

(4) A randomized \textbf{proof-of-concept trial} showing that score-plus-structured feedback improves counselors' subsequent independent resistance responses on blinded supervisor ratings.



\section{Related Work}

\paragraph{Client resistance and supervision scarcity.}
Client resistance, manifested as denying, avoiding, arguing, or ignoring, is an interactional in-session phenomenon that opposes therapeutic progress \citep{freud1912dynamics,chamberlain1984resistance}. Unresolved resistance reliably predicts poorer outcomes and premature termination \citep{beutler2002resistance,aviram2011resistance,button2015disentangling}. Therapists' spontaneous “righting reflex” (e.g., teaching, confronting, or persuading) can inadvertently escalate noncompliance \citep{patterson1985paradox,miller1993confrontation}. Even experienced clinicians may react with counter-hostility, miss perceived ruptures, or overestimate their own competence \citep{binder1997negative,safran2000negotiating,hara2015awareness,walfish2012selfassessment}. While competence gains typically demand individualized expert feedback on performance \citep{miller2001workshop,moyers2017rct,chow2015deliberate}, such supervision is costly and difficult to sustain; consequently, skills decay and unsupervised practice may consolidate errors \citep{schwalbe2014sustaining,eubanks2018rupture}.

\paragraph{AI-Assisted Psychotherapy Training.}
Table~\ref{tab:comparison} summarizes key differences between our work and prior AI systems (skill focus, feedback, resistance handling, and trial design). Prior work falls into three categories: automated skill assessment with metric-based feedback (e.g., MI coding) \citep{xiao2015rate,perezrosas2017understanding,ahmadi2021review,hershberger2021readmi}, response formulation assistance (rewriting replies, supervisory feedback, and practice tips) \citep{sharma2021partner,sharma2023hailey,chaszczewicz-etal-2024-multi,hsu2025care,xu2026firstharmaisupervisor}, and user studies showing real-time prompts improve in-session formulation \citep{hsu2025care,sharma2022human}. However, these studies have largely overlooked client resistance, which is a typical challenging moment in counseling, and none have demonstrated lasting gains in independent counselor performance or skill acquisition. In contrast, our system offers scoring and tailored feedback specifically for resistance, and our proof-of-concept study with practicing counselors shows it enhances their ability to manage resistance in subsequent independent sessions.

\section{ResistanceFeedback Framework}
\label{sec:framework}

\subsection{Framework Development}

To ground our feedback framework in authentic supervisory practice, we employed an expert consensus process~\citep{black1999consensus} with three credentialed senior supervisors, each possessing over 15 years of counseling experience.


We selected 20 representative resistance scenarios, each paired with a real counselor response. Without any predefined framework, the supervisors independently: (a) evaluated the overall quality of each response using a five-point scale from \textit{Strong Reject} to \textit{Strong Accept}, and (b) described the supervision process and core content they would deliver. Subsequently, all supervisors participated in a group meeting to align their perspectives. They first calibrated the overall quality ratings by establishing observable behavioral definitions for each level (e.g., one anchor for ``Strong Reject'' was directly arguing for correctness over the client's view). They then examined differences in the specific feedback content they had produced, and synthesized the common elements into a five-module feedback framework, with the name, boundaries, and logical order of each module. 

To refine and stabilize the framework, we conducted an iterative revision procedure. In each iteration, supervisors independently applied the current framework to 20 new resistance scenarios, providing both overall quality ratings and complete five-module feedback. They then reconvened to resolve disagreements and refine module definitions. This process was repeated for three iterations until the Fleiss’ $\kappa$ for overall ratings reached 0.80. The finalized five-module framework, together with the 60 scenarios and their expert-consensus ratings and generated feedback, was documented as examples in the annotation manual (Appendix A).



\subsection{Framework}

In collaboration with senior psychotherapy supervisors, we developed a resistance-focused feedback framework aimed at strengthening counselors’ ability to work effectively with client resistance. The framework draws on principles of deliberate practice~\citep{anders2008deliberate} and the supervisory function of formative feedback. It consists of five sequentially progressive and interrelated modules, each targeting a distinct cognitive step in the supervisory process.


\paragraph{Module 1: Interpreting the Interactional Process and the Meaning of Resistance.} This module aims to assist counselors in cognitively shifting the perception of resistance from an obstacle to be eliminated toward usable information that can guide subsequent intervention~\citep{beutler2002resistance}. Specifically, it helps counselors closely analyze the micro-interactional process within the dialogue and provides an explanation of why the resistance was activated at that particular moment, specifying the psychological function it served for the client. This step serves as the evidence-based conceptual foundation for the following feedback components.

\paragraph{Module 2: Anchoring the Effective Elements of the Response.} Building on the understanding of resistance developed in module 1, this module highlights the effective elements of the counselor’s response by identifying specific wording and analyzing the therapeutic mechanisms through which these interventions may have facilitated progress. By first recognizing existing strengths, the feedback provides a supportive entry point and establishes a psychologically safe foundation for subsequent constructive feedback~\citep{bordin1983working, watkins2014supervisory}.

\paragraph{Module 3: Pinpointing Areas for Improvement in the Response.} This module then identifies the precise counselor statement that may inadvertently weaken the therapeutic alliance or intensify client resistance. It focuses on examining how the client may perceive the response and how this perception could have contributed to increased defensiveness or disengagement.

\paragraph{Module 4: Revising Response Direction and Therapeutic Principles.} Integrating the analysis of the resistance episode, together with the identified strengths and limitations of the counselor's response, this module proposes revised therapeutic directions and guiding principles for subsequent intervention. Rather than prescribing specific wording, these principles articulate the underlying therapeutic stance and strategic focus that may better address the client's needs in the moment. They serve as a conceptual compass, bridging the analysis of the case to the generation of more effective alternative responses.


\paragraph{Module 5: Providing Alternative Responses.} Finally, the feedback offers a concrete and actionable alternative response. It provides a complete example of a therapeutic intervention that embodies the revised therapeutic principles and directions. By translating abstract concepts into executable language, this module enables counselors to see how the alternative approach could be enacted in the conversation.

Taken together, this five-module framework captures the core stages of supervisory feedback in challenging resistance episodes. It decomposes the supervisory reasoning process into interpretable components, illustrating how experienced supervisors understand, evaluate, and guide counselor responses at critical moments in psychotherapy.


\section{Data Collection}

Based on the proposed feedback framework, we annotated a resistance-focused supervision feedback dataset.

\subsection{Data Source}

We constructed a dataset comprising counselor responses to client resistance scenarios. We began with the ClientResistance~\citep{li-etal-2026-recap} dataset, which consists of conversation excerpts drawn from real-world counseling sessions, each ending with a client utterance expressing resistance. The dataset covers four major categories of client resistance (e.g., denying, avoidance, arguing, and ignoring) and was thoroughly de-identified through the removal of names, locations, dates, and other personally identifiable information.

To collect counselor responses, we recruited 124 counselors through online communities. Eligibility required at least a bachelor's degree in counseling, psychology, or a related field. All participants provided informed consent for the use of their responses in research and model development. Each resistance scenario was randomly assigned to a counselor, who was asked to provide the response they would most likely give in an actual counseling session. After removing empty, incomplete, and off-topic submissions, we obtained 10,100 valid counselor response–scenario pairs. Additional details are provided in Appendix B.

\subsection{Annotation Process}
\label{subsection:annotation_process}

To generate expert supervisory feedback for counselor responses, we recruited five senior counseling supervisors and trained them on the proposed five-module feedback framework. For each counselor response, annotators completed two tasks: (a) assigning an overall quality rating on a five-point scale ranging from \textit{Strong Reject} to \textit{Strong Accept}, and (b) composing a comprehensive five-module supervisory feedback following the finalized framework. In total, 5,010 counselor responses were annotated.

\noindent\textbf{Annotating overall quality ratings.} Each sample was independently rated by two randomly assigned annotators. Disagreements (40.0\% of all annotated samples) were resolved by an additional third annotator blinded to the initial ratings, with the final label determined by majority vote. For cases without a majority decision but with a maximum rating difference of two points across the three ratings (11.1\%), the median rating was adopted. The remaining 63 (1.2\%) highly contentious samples were resolved through consensus discussions among all five supervisors, and the resulting consensus score was used as the final label. Inter-annotator agreement, measured by the average pairwise weighted Cohen’s $\kappa$ across all annotator pairs that co-rated samples in the initial round, was 0.76.

\noindent\textbf{Crafting five-module feedback.} After the final rating was established, each sample was assigned to a primary annotator responsible for drafting the five-module feedback. The draft was then independently reviewed by two additional annotators. Reviewers evaluated the feedback according to a predefined quality-control rubric. Specifically, they assessed (1) whether the overall feedback was aligned with the assigned rating, (2) whether the interpretation of the client's resistance was clinically appropriate, (3) whether the identified strengths of the counselor's response were accurate, (4) whether the identified limitations of the response were accurate, (5) whether the proposed therapeutic directions and guiding principles were appropriate, and (6) whether the suggested alternative response was firmly grounded in the proposed therapeutic directions and guiding principles, and effectively compensated for the limitations identified in the counselor’s original response. For any criterion that the initial feedback failed, reviewers provided written comments and revision suggestions to the primary annotator. The feedback then underwent iterative rounds of revision and review until both reviewers independently judged all criteria as satisfactory. Only feedback that received approval from both reviewers across all evaluation dimensions was retained in the final dataset.


\subsection{Data Statistics}

Table~\ref{tab:data} summarizes the score distribution and expert-annotated feedback length statistics of the corpus. The labels skew toward intermediate categories: weak accept (34.8\%) and weak reject (29.5\%) predominate, while extremes are less frequent (-2: 8.8\%; +2: 7.2\%), with neutral accounting for 19.8\%. The overall mean score is near zero ($0.02\pm1.13$). Expert feedback varies considerably in length across modules, with annotators devoting the most supervisory emphasis to identifying inappropriate aspects of the counselor response (Module 3) and reformulating response principles tailored to the specific context (Module 4). Beyond feedback length, we observe that crowd-collected counselor responses average $45\pm30$ characters, whereas expert-generated alternative replies are substantially longer ($92\pm36$ chars), suggesting that experts tend to produce more elaborated replies when responding to client resistance.

\begin{table}[]
\centering
\scalebox{0.9}{
\begin{tabular}{lr||cr}
\toprule
              & Num (Ratio)   &          & Avg. Len. \\
\midrule
Strong Reject & 443 (8.8\%)   & M1 & $207_{111}$     \\
Weak Reject        & 1476 (29.5\%) & M2 & $182_{121}$     \\
Borderline    & 990 (19.8\%)  & M3 & $286_{197}$     \\
Weak Accept        & 1742 (34.8\%) & M4 & $286_{216}$     \\
Strong Accept & 359 (7.2\%)   & M5 & $92_{36}$       \\
\midrule
Total         & 5010 (100\%)  & Total    & $1053_{650}$  \\
\toprule
\end{tabular}}
\caption{Score distribution and feedback length statistics of the annotated corpus.}
\label{tab:data}
\end{table}

\section{Experiment}

\begin{table*}[t]
\centering
\scalebox{0.8}{
\begin{tabular}{c|ccccccc|cccc}
\toprule
\multirow{2}{*}{\textbf{Model}} & \multicolumn{7}{c}{\textbf{Score Prediction}}                                                                          & \multicolumn{4}{c}{\textbf{Feedback Generation}}          \\
                                & \textbf{Acc} & \textbf{F1(M)} & \textbf{F1(-2)} & \textbf{F1(-1)} & \textbf{F1(0)} & \textbf{F1(+1)} & \textbf{F1(+2)} & \textbf{B-4} & \textbf{R-1} & \textbf{R-2} & \textbf{R-L} \\
\midrule
\multicolumn{12}{c}{\textit{BASELINE: ZERO-SHOT PROMPTING}}     \\
\midrule
GPT-5.2                         & 48.48        & 34.88          & 25.32           & 56.07           & 33.63          & 59.36           & 0.00            & 23.61        & 49.78        & 22.58        & 29.19        \\
Claude-Sonnet-4-6               & 47.95        & 41.57          & 72.58           & 65.20           & 29.78          & 36.84           & 3.45            & 21.49        & 45.68        & 20.72        & 26.23        \\
Qwen2.5-7B-Instruct             & 36.53        & 24.56          & 6.35            & 43.04           & 24.56          & 45.32           & 3.51            & 19.68        & 39.93        & 19.96        & 24.92        \\
Qwen2.5-14B-Instruct            & 38.94        & 28.21          & 18.92           & 41.21           & 29.90          & 51.00           & 0.00            & 25.28        & 49.88        & 25.56        & 32.02        \\
Qwen2.5-32B-Instruct            & 40.26        & 25.70          & 0.00            & 32.97           & 41.10          & 54.44           & 0.00            & 25.88        & 50.04        & 25.72        & 33.21        \\
Qwen2.5-72B-Instruct            & 31.44        & 20.59          & 0.00            & 35.67           & 28.99          & 38.29           & 0.00            & 16.24        & 44.21        & 21.57        & 23.28        \\
Llama-3.1-8B-Instruct           & 38.28        & 21.07          & 30.77           & 12.55           & 7.73           & 54.31           & 0.00            & 23.34        & 46.92        & 24.00           & 30.58        \\
Llama-3.1-70B-Instruct          & 39.47        & 20.79          & 0.00            & 19.75           & 18.93          & 58.60           & 6.67            & 7.84         & 31.11        & 17.28        & 12.66        \\
\midrule
\multicolumn{12}{c}{\textit{BASELINE:FEW-SHOT (K=5) PROMPTING}}  \\
\midrule
GPT-5.2                         & 57.35        & 47.65          & 62.39           & 66.67           & 39.19          & 63.12           & 6.90             & 25.37        & 50.60         & 25.17        & 32.32        \\
Claude-Sonnet-4-6               & 51.52        & 49.76          & 67.02           & 56.56           & 25.12          & 52.78           & \textbf{47.33}           & 24.36        & 50.36        & 24.54        & 31.13        \\
Qwen2.5-7B-Instruct             & 45.17        & 22.96          & 0.00               & 47.55           & 5.03           & 58.94           & 3.28            & 27.86        & 53.93        & 29.91        & 35.72        \\
Qwen2.5-14B-Instruct            & 42.12        & 27.78          & 5.80             & 48.29           & 32.79          & 52.01           & 0.00               & 29.31        & 54.8         & 30.18        & 37.74        \\
Qwen2.5-32B-Instruct            & 50.60         & 36.21          & 5.71            & 55.94           & 30.51          & 62.20            & 26.67           & 30.36        & 55.11        & 30.69        & 38.24        \\
Qwen2.5-72B-Instruct            & 46.89        & 33.41          & 16.44           & 37.75           & 30.11          & 63.56           & 19.18           & 29.89        & 55.83        & 30.78        & 38.49        \\
Llama-3.1-8B-Instruct           & 39.47        & 30.13          & 37.70            & 31.10            & 29.45          & 52.38           & 0.00               & 19.60         & 47.56        & 23.96        & 25.90         \\
Llama-3.1-70B-Instruct          & 37.48        & 31.06          & 30.38           & 47.66           & 2.65           & 44.97           & 29.63           & 29.67        & 53.38        & 30.76        & 37.82        \\
\midrule
\multicolumn{12}{c}{\textit{ABLATION}}                  \\
\midrule
M\textsubscript{w/o-SFT}                         & 35.89        & 26.9           & 18.92           & 40.65           & 35.01          & 39.90            & 0.00               & 21.74        & 49.32        & 26.38        & 33.29        \\
M\textsubscript{w/o-CPT}                         & 65.83        & 60.00             & \textbf{71.33}           & \underline{70.04}           & 45.64          & 73.00              & \underline{40.00}              & 36.31        & 61.60         & 38.06        & 44.25        \\
M\textsubscript{w/o-SCORE}                    & -            & -              & -               & -               & -              & -               & -               & 35.59        & 60.56        & 36.73        & 44.40         \\
M\textsubscript{w/o-FEEDBACK}                   & 65.70         & 58.82          & 66.67           & 69.70            & \textbf{54.60}           & \textbf{74.16}           & 28.99           & -            & -            & -            & -            \\
\midrule
\multicolumn{12}{c}{\textit{MAIN}}                              \\
\midrule
M\textsubscript{\textbf{BEST}}                    & \textbf{67.42}        & \textbf{61.73}          & \underline{71.30}            & \textbf{74.24}           & \underline{52.09}          & \underline{73.68}           & 37.33           & \textbf{37.60}         & \textbf{61.74}        & \textbf{38.28}        & \textbf{45.78}  \\
\bottomrule
\end{tabular}}
\caption{Main results, baseline comparisons, and ablation study on the test set. The main pipeline consists of CPT followed by SFT with both score prediction and feedback generation objectives. Baselines include zero-shot and few-shot (k=5) prompting using both closed- and open-source models. Ablations remove either CPT or SFT from the full pipeline, or use only score or only feedback during SFT. Performance is evaluated on score prediction via Accuracy, Macro-F1, and per-class F1, and feedback generation via BLEU-4, ROUGE-1/2/L.}
\label{tab:prompting_results}
\end{table*}

We leverage the ResistanceFeedback data to train an automated model that provides counselors with feedback on their responses in resistance scenarios.

\subsection{Problem Definition}

We formally define our task as follows. Let $D = \{(h_i, r_i, s_i, f_i)\}$ denote the ResistanceFeedback dataset, where $h_i$ is a snippet of historical dialogue between a counselor and a client, ending with the client's expression of resistance; $r_i$ is a counselor's response to that scenario; $s_i$ is the expert rating assigned to the counselor's response; and $f_i$ is the corresponding expert-written feedback, which consists of five modules: (1) interpretation and analysis of the client's resistance, (2) effective response identification, (3) ineffective response pinpointing, (4) working principle revision, and (5) alternative response modeling.

The task is to learn a generative model $p_\theta(s, f \mid h, r)$ that, given a resistance scenario $h$ and a counselor response $r$, produces an overall quality rating $s$ for the response, together with a structured five-module feedback sequence $f$ that mirrors the supervisory process of experts.

\subsection{Data Split}

Our corpus comprises 5,010 labeled examples and 5,090 unlabeled contexts. The labeled data were stratified by quality ratings and split into \(\mathcal{D}_{\text{train}}\), \(\mathcal{D}_{\text{valid}}\), and \(\mathcal{D}_{\text{test}}\) (70:15:15). Split-wise label statistics are summarized in Appendix C.


\begin{table*}[]
\centering
\scalebox{0.73}{
\begin{tabular}{lccccccccc}
\toprule
       & \textbf{Align}        & \textbf{Interpretation}        & \textbf{Strength}        & \textbf{Limitation}        & \textbf{Direction}        & \textbf{Alternative}        & \textbf{Overall}   & \textbf{Actionability} & \textbf{Safety\%} \\
\midrule
GPT-5.2    & $4.86\pm0.71$ & $4.37\pm0.68$ & $4.50\pm0.60$ & $4.43\pm0.60$ & $4.81\pm0.54$ & $4.40\pm0.45$ & $4.53\pm0.51$ & $4.84\pm0.42$     & 91                 \\
Claude-Sonnet-4-6 & $4.82\pm0.37$ & $4.21\pm0.54$ & $4.51\pm0.52$ & $4.42\pm0.59$ & $4.74\pm0.43$ & $4.42\pm0.53$ & $4.48\pm0.52$ & $4.88\pm0.26$     & 92                 \\
Ours   & \bm{$4.95\pm0.39$} & \bm{$4.49\pm0.45$} & \bm{$4.52\pm0.58$} & \bm{$4.62\pm0.52$} & \bm{$4.83\pm0.38$} & \bm{$4.44\pm0.53$} & \bm{$4.66\pm0.44$} & \bm{$4.89\pm0.26$}     & \textbf{94} \\
\bottomrule
\end{tabular}}
\caption{Human expert ratings of feedback from our model, GPT-5.2, and Claude-Sonnet-4-6 on stratified test cases. Ratings are reported as Mean $\pm$ SD.}
\label{tab:feedback_abs_human}
\end{table*}

\subsection{Methodology}

We propose a progressive two-stage training framework that leverages both expert-annotated and unlabeled data to improve the accuracy of evaluating therapist responses and the quality of supervisory feedback. Our approach adopts Qwen2.5-14B-Instruct as the foundational backbone.

\paragraph{Stage 1: Domain-Adaptive Continual Pre-Training on Unannotated Counseling Dialogue.}


To facilitate the adaptation of general-purpose large language models to the specific domain of psychological counseling, we initiate domain-adaptive continual pre-training on all raw multi-turn dialogue corpora devoid of feedback annotations, encompassing both labeled and unlabeled instances. This phase employs LoRA with a rank of 16 and a scaling factor of 32, strategically preserving the model’s intrinsic knowledge while curbing catastrophic forgetting. The training is driven by the standard next-token prediction cross-entropy loss, computed across all conversational tokens, which effectively imbues the model with the specialized terminology, affective cues, and intervention strategies inherent to resistance-laden interactions. Conducted over a single epoch, this process yields a robustly initialized model, poised for subsequent multi-task supervised fine-tuning.

\paragraph{Stage 2: Multi-Task Supervised Fine-tuning on Expert Annotated Data.}

Building upon the continually pre-trained model, we fine-tune the model on the labeled dataset. Each training instance is formatted following the instruction-tuning paradigm, where the model is trained to generate both a rating and the corresponding feedback, conditioned on the dialogue history and the target counselor response utterance. The overall training objective is the standard cross-entropy loss, formulated as the arithmetic mean of the rating-prediction loss and the feedback-generation loss.

We apply LoRA for parameter-efficient fine-tuning, injecting trainable rank-decomposition matrices into the query, key, value, and output projection layers with rank \(r=16\) and scaling factor \(\alpha=32\). The model is trained for up to 3 epochs using AdamW with a learning rate of \(1\times10^{-4}\), and early stopping is performed on the validation loss with a patience of 5 evaluation steps, restoring the checkpoint with the lowest loss. 

\subsection{Baselines}

We compare our model against zero-shot and few-shot prompting with general LLMs, including two closed-source models (GPT-5.2, Claude-Sonnet-4.6) and six open-source instruction-tuned models, specifically the Qwen2.5 series (7B/14B/32B/72B) and Llama3.1 families (8B/70B). Zero-shot prompts contain only the task instruction and target dialogue. Few-shot prompts are augmented with $K = 5$ score-stratified exemplars from the training set.


\subsection{Ablation Studies}

To better understand what underpins our model's superior performance, we performed a thorough ablation analysis that systematically isolates and evaluates (1) the impact of continued pre-training on counseling data and (2) the complementary dynamics between score-based and feedback-based learning objectives. We also evaluated the incremental gain from leveraging expert annotations (Appendix C).

\section{Results}

\subsection{Evaluation Protocol} 

We evaluate models on the held‑out test set along score prediction and feedback quality. For the former, we report exact‑match accuracy and macro‑F1. For the latter, lexical overlap with expert references (BLEU/ROUGE) is a secondary metric. As the primary automatic audit, three supervisors rated stratified test outputs (N = 200) reference‑free on 5‑point Likert scores per module (as in §~\ref{subsection:annotation_process}), overall quality, actionability, and clinical safety (pass/fail), with inter-rater agreement ranging from $.805$ to $.834$.

\subsection{Experimental Results}

Table~\ref{tab:prompting_results} reports main results, baselines, and ablations. Table~\ref{tab:feedback_abs_human} shows human expert ratings of feedback from our model, GPT‑5.2, and Claude‑Sonnet‑4.6. Additional results are in Appendix C.

\noindent\textbf{Our model outperforms all prompting baselines on both scoring and feedback generation.} The full pipeline reaches 67.42\% accuracy and 61.73 macro-F1, a substantial margin over the strongest few-shot baselines (GPT-5.2: +10.07 accuracy; Claude-Sonnet-4.6, +11.97 macro-F1). Per-class F1 is strong on -1/+1/-2 (74.24/73.68/71.30), while F1(+2)=37.33 reflects residual difficulty in recognizing excellence. On feedback generation, reference-based lexical overlap is competitive (BLEU-4 37.60, ROUGE-L 45.78; ${+}12.23$/${+}13.46$ vs.\ GPT-5.2 few-shot).
Human expert ratings further validate that our model attains the best mean on every content dimension and on overall quality (\(4.66\pm0.44\)), with the clearest margins on score-feedback consistency (4.95) and accurate localization of counter-therapeutic moves (4.62). Paired analyses indicate overall gains of $+0.13$ over GPT-5.2 (Holm-adjusted $p = .031$) and $+0.18$ over Claude-Sonnet-4.6 (Holm-adjusted $p = .017$). The few-shot systems also receive high absolute scores (overall 4.48--4.53; actionability 4.84--4.88), indicating that structured feedback under the shared protocol is generally judged useful. Notably, our model achieves the highest safety pass rate (94\%), demonstrating high adherence to safety guardrails under simulated counseling interactions.

\noindent\textbf{CPT serves as a useful domain prior, while SFT constitutes the primary driver of task competence.} CPT alone (without SFT) collapses to 35.89\% Accuracy and 26.90 Macro-F1, with weak feedback (BLEU-4 21.74, ROUGE-L 33.29), which is comparable to or worse than the untuned base under zero-shot prompting. In contrast, SFT alone (without CPT) already performs strongly (65.83\% Acc, 60.00 Macro-F1; BLEU-4 36.31, ROUGE-L 44.25). Adding CPT on top yields a further +1.59 Accuracy and +1.73 Macro-F1, with small but consistent gains on feedback (BLEU-4 +1.29, ROUGE-L +1.53). In terms of efficiency, CPT requires only 1.2 GPU-hours compared to 25.1 GPU-hours for SFT on a single 80GB GPU. Given that CPT introduces a mere 4.7\% computational overhead relative to SFT while delivering uniform performance gains, its inclusion is cost-effective.

\noindent\textbf{Joint multi-task SFT provides complementary benefits for accurate score prediction and high-quality feedback generation.} Training with only the score objective reaches 65.70\% Accuracy, close to the full model on aggregate accuracy, but trails on Macro-F1 (58.82 vs. 61.73), largely due to a weaker extreme positive class (F1(+2) 28.99 vs. 37.33). Training with only the feedback objective yields solid generation scores (BLEU-4 35.59, ROUGE-L 44.40) that remain below the joint model (37.60/45.78). These results indicate that feedback supervision regularizes minority-class scoring, while score supervision slightly improves feedback fidelity, supporting the design of jointly predicting both targets.

\subsection{Error Analysis}


Error analysis on the best model's test-set performance (Appendix C) revealed that scoring errors primarily arise from boundary and intensity calibration, rather than directional confusion: 60.2\% involve neutral-boundary confusion among -1, 0, +1, 26.8\% are extreme softening (-2→-1 or +2→+1), and only 7.3\% are polarity reversals.


The model exhibits two systematic biases. First, it is conservative about excellence: short but high-quality +2 replies are routinely downgraded to +1. For example, the response “\textit{It sounds really exhausting, like no matter how hard you try, you can't see the end of it, right?}” receives a +2 from human annotators, who highlight its \textit{solid emotional tracking with space for correction}; the model assigns +1, characterizing it as \textit{simplifying the experience to effort is futile with a leading question}. Second, the model is overly sensitive to advice-giving. A response such as “\textit{…you're feeling really distressed… can we try a compromise?}” is rated 0 by humans (\textit{moderate empathy, slightly early advice but still neutral}), while the model fixates on \textit{compromise as a strong prescriptive push} and downgrades it to -1.

\section{Proof-of-Concept Trial with Human Counselors}

To evaluate our automated feedback system as a scalable training tool, we conducted a proof-of-concept study with a between-subjects pre-test/post-test design. Participants were randomly assigned to Control ($N=36$), Score-only ($N=38$), or Experimental ($N=36$). All participants read resistance scenarios and wrote responses. The experimental group received both a score and structured five‑module feedback; the score‑only group received only a score; and the control group received no personalized feedback. This design directly tests whether structured feedback provides incremental value beyond numerical scores and repeated practice alone, while leaving module necessity, ordering, and individual module contributions for future work.

\subsection{Study Design}



\paragraph{Participant Recruitment.} We recruited 110 Chinese practicing counselors (55.6\% female; mean age = $26.37\pm3.97$) through online platforms and practitioner communities. Eligibility required at least a bachelor's degree in counseling and independent practice qualification (mean hours = $142.6\pm234.4$). Participants were randomly assigned to one of experimental, score‑only, or control conditions.






\paragraph{Testing and Practicing Data Curation.} 


To ensure the quality of training materials and the generalizability of test items, three expert supervisors curated a set of 60 scenarios from the unannotated ClientResistance corpus, stratified equally across resistance types. Additionally, they constructed separate pre- and post-test scenarios (3 per type per phase) to evaluate performance on novel items.

\paragraph{Experimental Procedure.} 

The study comprised three sequential phases: 


\textbf{Phase I: Pre-test Assessment.} In this stage, all participants completed a pre-test designed to assess their competence in responding to client resistance. For each client resistance scenario, participants were presented with transcript excerpt culminating in a client resistance expression. They were instructed to type, in their own words, the therapeutic response they would deliver if they were the counselor in that moment.


\textbf{Phase II: Intervention.} Participants were asked to complete 60 training scenarios, each requiring them to read a client resistance case and type an appropriate counselor response. The full-feedback group received a score plus structured five-module feedback, the score-only group received a score only, and the control group received no feedback on their responses.


    

%

\textbf{Phase III: Post-test Assessment.} All participants returned one week later to complete a post-test, which followed the same format as the pre-test.


\paragraph{Evaluation.} 

Three licensed supervisors independently rated all de-identified pre- and post-test responses on a 5-point Likert scale across four dimensions (respect for autonomy, stance alignment, emotional resonance, and conversational orientation), each critical for responding to client resistance~\citep{westra2018using, newman1994understanding}. Inter‑rater ICC, ranged from 0.86 to 0.89 across the four dimensions.


\subsection{Results Analysis}

\begin{figure}
    \centering
    \includegraphics[width=1.0\linewidth]{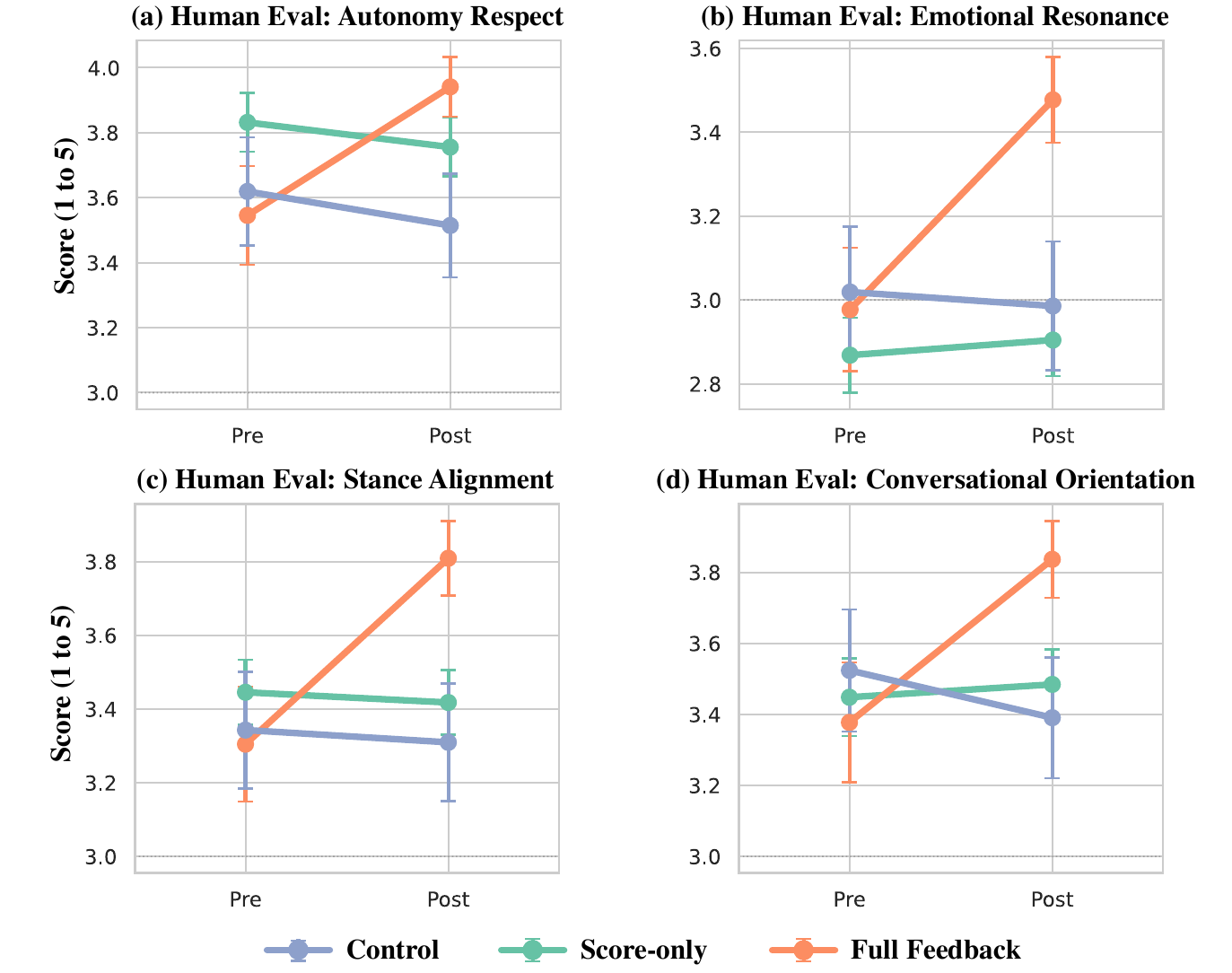}
    \caption{Pre-post changes in counselor response quality under human evaluation of autonomy respect, emotional resonance, alliance alignment, and conversational direction across all three groups. Error bars represent standard error of the mean (SEM).}
    \label{fig:pre-post}
\end{figure}

\paragraph{Improvement in the ability to manage client resistance through training with AI‑provided scores and structured feedback (Figure~\ref{fig:pre-post}).}

Mixed ANOVA (Group × Phase) revealed significant Group × Phase interactions across all four dimensions ($F(2, 107) = 12.93$ to $14.17$, all $p < .001$, $\eta^2_p = .195$ to $.209$). Specifically, full-feedback trainees showed significant pre-to-post gains across all dimensions ($\Delta = +0.40$ to $+0.51$, all $p < .001$, $d = 0.80$ to $1.01$). In contrast, the score-only group showed no significant improvements ($|\Delta| \leq 0.08$, $p \geq .18$), indicating that scores alone did not yield detectable improvements. The control group also showed no significant changes, except for a decline in conversational orientation ($\Delta = -0.13^{*}$, $d = 0.53$; all other $|\Delta| \leq 0.11$, $p > .10)$, suggesting a possible natural decay without training. Beyond within-group gains, direct between-group contrasts on change scores constituted the primary headline effects: full feedback markedly surpassed the score-only condition (Hedges' $g = 0.91$ to $1.17$, Holm-adjusted $p \leq .001$) and the control condition (Hedges' $g = 1.24$ to $1.38$, all Holm-adjusted $p < .001$).

\paragraph{Training effects from the Full Feedback condition are consistently positive across all resistance types and evaluation dimensions (Appendix D).}


Full-feedback training produced significant pre-post gains in 13/16 resistance-metric combinations (paired t-tests, $p < .05$; $d = 0.45$ to $0.95$), with the largest effects for Emotional Resonance and Stance Alignment under Denying ($\Delta=+0.46$, $d=0.95$ and $0.89$). Improvement magnitudes did not differ significantly by resistance type (one-way ANOVAs, all $p > .27$). Descriptively, Arguing showed the strongest numerical gains ($\Delta=+0.64$ to $+0.75$), whereas Avoidance and Ignoring showed more modest improvements.

\paragraph{Participants reported positive perceptions and enhanced self-efficacy following the training (Appendix D).} Following the experiment, experimental-group participants completed a survey assessing feedback helpfulness, actionability, and confidence in handling resistance. Results showed that 90.5\% agreed the feedback was helpful and actionable, while 76.2\% reported increased confidence in managing client resistance post-training.


\section{Conclusion}

We present an end-to-end AI coaching system that translates expert supervisory practice into a scalable, privacy-preserving tool for training counselors to respond to client resistance. We constructed a large-scale dataset of real counselor responses paired with expert scores and structured five-module feedback, and fine-tuned an open-source 14B model that substantially outperforms strong prompting baselines on both scoring and feedback generation. A proof-of-concept trial further shows that self-practice with score-plus-feedback improves counselors' actual responses.

\section*{Acknowledgments}

This work was supported by the Key R\&D Program of Zhejiang (Grant No. 2025C01104), the Scientific Research Project of Westlake University (Grant No. WU2026A002), and the 76th General Program of the China Postdoctoral Science Foundation (Grant No. 2024M76934). The authors gratefully acknowledge their financial support. We also sincerely thank all annotators for their dedication and valuable contributions, and the reviewers for their careful review and constructive comments and suggestions.

\section*{Ethics Statement}
\label{sec:ethics}

\paragraph{Institutional review and informed consent.}
All human subjects of this research, including counselor response collection for dataset construction and the proof-of-concept training trial, were reviewed and approved by the Institutional Review Board of our institution.
All participating counselors provided written informed consent prior to enrollment.
Consent materials described the study purpose, procedures, voluntary participation, right to withdraw without penalty, data uses for research and model development, and risks or benefits in language appropriate for professional participants.
No psychotherapy clients were recruited as research participants.
Client-originating dialogue excerpts used as training and practice scenarios were drawn from a previously curated, de-identified corpus (Appendix~\ref{appendix: data_annotation}).

\paragraph{Privacy, de-identification, and data governance.}
Materials in \textsc{ClientResistance} / \textsc{ResistanceFeedback} were de-identified prior to researcher access and counselor response collection by removing or generalizing names, locations, dates, contact information, workplace identifiers, and other directly identifying attributes. 
Counselor-authored responses and expert feedback are stored under study IDs rather than real names.
Because counseling dialogue can retain residual quasi-identifiers or sensitive clinical content even after redaction, public release is limited to: (i)~the five-module framework and annotation guidelines; (ii)~model weights or adapters suitable for local deployment; and (iii)~a research data access tier under a data-use agreement that prohibits re-identification attempts, clinical deployment without local governance review, and redistribution beyond approved collaborators.

\paragraph{Intended use and misuse risks.}
The system is designed strictly as a \textbf{training and supervision aid for counselors}.
It is \emph{not} a replacement for licensed clinical supervision, \emph{not} an autonomous therapist, and \emph{not} a crisis or suicide-intervention service. As in our proof-of-concept curation, scenarios involving active suicidal or self-injurious crisis are excluded from automated practice loops. We recommend human supervisor review whenever risk content appears.
Researchers and practitioners must not deploy the system for direct client-facing counseling without additional clinical validation or safety monitoring.

\paragraph{Annotator and participant welfare.}
Expert annotators and proof-of-concept participants were practicing counseling professionals compensated for their time according to local norms.
Annotation and practice materials could contain emotionally difficult content. Participants could skip items and contact the study team.
No deception was used.

\paragraph{Broader impact.}
Used as intended, the system may expand access to structured, behavior-specific practice feedback where expert supervision is scarce, potentially reducing skill decay and consolidation of counter-therapeutic habits.
We encourage future work on client-level outcomes, long-term skill retention, and fairness across counselor experience levels and clinical populations.

\section*{Limitations}

\paragraph{Language and cultural scope.} All scenarios, annotations, model training, and proof-of-concept participants are situated in a Mandarin Chinese counseling context. Expressions of client resistance and norms for therapeutically appropriate responses are culturally contingent; consequently, cross-lingual and cross-cultural generalization should not be assumed without dedicated validation.

\paragraph{Data sparsity for extreme scores.} The distribution of counselor response quality in our annotated corpus skews away from extremes, with strong reject and strong accept categories being comparatively rare. While this reflects the natural prevalence of such responses in real-world practice, it nevertheless limits the model's ability to reliably recognize extreme-quality replies. We have collected additional unlabeled counselor responses that remain unannotated; future work could leverage these data through semi-supervised or self-training approaches to further improve performance on minority classes.

\paragraph{Proof-of-concept design constraints.} The proof-of-concept evaluation relies on counselors typing responses to static dialogue vignettes rather than engaging in real-time sessions under live conditions. While written vignette performance provides informative signals, it serves only as an incomplete proxy for actual in-session behavior, as it abstracts away factors (e.g., time pressure, affective arousal, and relational history) that may substantially influence counselor performance in practice. Transferability to real counseling interactions and downstream outcomes (e.g., working alliance, dropout, symptom change) thus remains untested. Moreover, participants in our experiment had relatively limited average clinical experience, which may bound external validity for senior practitioners.

\appendix

\section{Framework Development}
\label{appendix: framework}

\subsection{Expert Panel}
\label{app:framework-panel}

Three credentialed senior counseling supervisors participated throughout framework development. Each had over 15 years of Mandarin clinical practice, formal supervisor qualifications, and substantial supervisory experience. Their orientations spanned psychodynamic, humanistic, and integrative CBT-informed supervision.

\subsection{Three-Stage Consensus Procedure}
\label{app:framework-process}

We followed a structured expert-consensus design with a pre‑specified stopping rule.

\paragraph{Stage~1: Free-form supervision of seed scenarios.}
We sampled 20 representative resistance scenarios from the ClientResistance pool, each paired with a real counselor reply. Each supervisor independently (a) assigned an overall five‑point quality rating (\textit{Strong Reject} to \textit{Strong Accept}), and (b) wrote free‑text supervision covering what to notice, reinforce, change, and say instead. No templates or rubrics were provided, to elicit authentic reasoning pre‑structure.

\paragraph{Stage~2: Consensus meeting for score anchors and module synthesis.}
Supervisors then convened for a facilitated calibration meeting.
They first reconciled overall ratings by drafting observable behavioral anchors for each of the five score levels, including explicit boundaries with adjacent levels (e.g., Strong Reject requires clear alliance rupture risk or marked resistance intensification. ``not good enough'' is not $-2$).
They next compared the free-form feedback they had produced, extracted recurring supervisory moves, and synthesized them into five ordered modules with names, inclusion and exclusion boundaries, and a fixed logical sequence mirroring the supervisory chain:
\begin{center}
\small
M1 (interpret resistance)
$\;\rightarrow\;$
M2 (anchor strengths)
$\;\rightarrow\;$
M3 (pinpoint limitations)
$\;\rightarrow\;$
M4 (revise principles)
$\;\rightarrow\;$
M5 (model alternative).
\end{center}
The ordering is intentional: functional understanding of the resistance (M1) precedes evaluation of the counselor (M2, M3); abstract directional repair (M4) precedes a speakable alternative (M5).

\paragraph{Stage~3: Iterative refinement ($3$ rounds $\times$ $20$ scenarios).}

Supervisors independently applied the draft to 20 new scenarios per round (60 total, disjoint from Stage 1), scoring and producing full five‑module feedback for each. After each round, they met to (i) resolve rating disagreements, revising anchors as needed; (ii) align module feedback and edit definitions where boundary ambiguity emerged; and (iii) update the manual. Agreement rose steadily (Fleiss's $\kappa$ = 0.73 → 0.78 → 0.81). The process terminated after round 3, meeting the pre‑specified $\kappa \geq 0.80$ criterion with stable convergence.

\paragraph{Representative revisions.}
Early drafts conflated identifying problems in the response with prescribing what stance to take next. The revision restricted M3 to analyzing primary problems through citing the problematic utterance, explaining its mechanism, and specifying the likely interactive consequence. All directional shifts and transferable principles were moved to M4. Client-directed wording was forbidden in M4 and reserved for M5. Moreover, the meeting added a rule to clarify the boundary between zero and minus one. Supervisors should not default to zero when a response shows a clear helpful or harmful tendency. A score of minus one should be assigned when counter‑therapeutic elements outweigh helpful ones, even if rupture risk is not yet severe.

\subsection{Annotation Manual}

Table~\ref{tab:framework-anchors} provides a condensed version of the rubric anchors, adapted from the original Chinese for presentation. Table~\ref{tab:framework-modules} summarizes the five-module specification. Each module is defined by its core content, inclusion criteria, exclusion boundaries, and writing guidelines. The framework applies exclusively to the counselor's immediate next‑turn reply following a resistance utterance, rather than to the entire session, prior counselor responses, or client behavior.

\begin{table*}[t]
\centering
\small
\begin{tabular}{clp{13cm}}
\toprule
Score & Label & Behavioral definition and adjacent-level boundary \\
\midrule
$-2$ & Strong Reject &
Likely to rupture the alliance or markedly intensify resistance (confrontation, rebuttal, criticism, heavy persuasion/moralizing/labeling, dismissal of affect, reclaiming autonomy under pressure).
Boundary: merely ``not good enough'' without clear harm risk $\to$ not $-2$. \\
$-1$ & Weak Reject &
Counter-therapeutic elements outweigh helpful ones (partial empathy then premature advice/explanation; mild persuasion; topic shift that flattens the resistance moment).
Boundary: probable rupture/escalation $\to$ $-2$; help and harm roughly cancel $\to$ $0$. \\
$0$ & Borderline &
Mixed or low-impact: safe but empty uptake, or small strengths paired with small problems.
Boundary: do not default to $0$ when a clear helpful or harmful tendency is visible. \\
$+1$ & Weak Accept &
Predominantly helpful with residual misses (accurate empathy without escalation; secondary surface-level or mistimed invitations; resistance function not named).
Boundary: warmth without engaging the resistance function $\to$ at most $+1$; problems outweighing strengths $\to$ $-1$. \\
$+2$ & Strong Accept &
Skillful engagement with the resistance itself: validates affect, preserves autonomy, keeps workable direction; near-demonstrative quality.
Boundary: strong warmth that never addresses the resistance function $\to$ $+1$. \\
\bottomrule
\end{tabular}
\caption{Five-point overall-quality rubric, translated from Chinese and condensed for presentation in this paper.}
\label{tab:framework-anchors}
\end{table*}

\begin{table*}[t]
\centering
\scalebox{0.95}{
\begin{tabular}{cp{4.5cm}p{3.5cm}p{3.5cm}p{4cm}}
\toprule
\textbf{} & \textbf{Focus} & \textbf{Include} & \textbf{Exclude} & \textbf{Write} \\
\midrule
\textbf{M1}
&
Observable resistance behavior in context, plus evidence-based hypotheses about its interactional function (e.g., protecting against shame, preserving control, testing trust).
&
Behavioral evidence tied to the client's key utterances; protective or adaptive framing.
&
Evaluation of the counselor reply; diagnosis or unsupported deep-history speculation; advice or alternative wording.
&
Evidence first, then tentative function language (e.g., may / seems); avoid moralizing the client as uncooperative.
\\
\midrule
\textbf{M2}
&
Already-helpful counselor moves and why they matter for alliance or de-escalation.
&
Concrete techniques (affect reflection, stance acceptance, autonomy support, naming tension) with obligatory quotation marks around cited counselor wording.
&
Over-praising neutral or minimally acceptable moves as if they were exemplary, especially on negative replies; unsolicited suggestions for improvement; general principles or full model replies.
&
Each strength $=$ quote $+$ technique name $+$ interactional function; on low-quality replies, acknowledge only minimal factual positives.
\\
\midrule
\textbf{M3}
&
Statements or strategy that constrain progress or risk reinforcing resistance, plus the likely interactional consequence.
&
Verbatim problem spans covering problematic moves such as confrontation, persuasion, premature explanation or advice, reclaiming client autonomy, sidestepping challenges, or probing affect at inopportune moments.
&
Over-pathologizing ordinary exploration/clarification; principles and model replies; unsupported motive-reading of the counselor.
&
Quote $\to$ mechanism $\to$ consequence; prioritize 1--2 primary problems; on $+2$ cases, limit to fine-grained misses rather than inventing severe faults.
\\
\midrule
\textbf{M4}
&
Redirected therapeutic focus and transferable principles that can license an alternative reply.
&
An explicit ``from A to B'' directional shift matched to this resistance type; actionable criteria (e.g., meet the challenge before exploring affect; name the protective function; preserve autonomy; defer problem-solving).
&
Lecture-like theory dumps; verbatim client-directed scripts (reserved for M5); new agendas disconnected from M3.
&
Principles must be checkable in supervision and must entail M5.
\\
\midrule
\textbf{M5}
&
One client-directed alternative utterance instantiating M4 and repairing the M3 gap.
&
Speakable first-person counselor language covering resistance engagement plus an autonomy-preserving invitation.
&
Supervisor-facing commentary; multiple competing scripts; reintroduction of strategies rejected in M3.
&
Usually 1--3 sentences; case-specific rather than generic empathy templates; traceable to M4 without additional explanation.
\\
\bottomrule
\end{tabular}}
\caption{Five-module feedback writing guidelines, adapted and condensed from the original Chinese for paper presentation.}
\label{tab:framework-modules}
\end{table*}

\section{Data Annotation}
\label{appendix: data_annotation}

\subsection{ClientResistance Dataset}

The scenario backbone of \textsc{ResistanceFeedback} is the \textsc{ClientResistance} corpus of de-identified excerpts from real-world Mandarin counseling sessions.
Each excerpt comprises a short multi-turn dialogue history that culminates in a client utterance expressing resistance to the counselor's preceding intervention or to the therapeutic process more broadly.
Excerpts were screened to ensure that the terminal client turn is interactionally interpretable as resistance and that sufficient preceding context is available for a counselor to formulate a next response.

\paragraph{Resistance taxonomy.}
Following observational coding traditions that treat resistance as an in-session interactional phenomenon, scenarios are organized into four major categories (with finer subtypes used for stratified sampling and analysis):
\begin{itemize}
  \item \textbf{Denying}: disagreement, minimization, hesitation about change, or refusal to accept the counselor's framing;
  \item \textbf{Avoidance}: topic shifts, boundary-setting that blocks exploration, or withdrawal from emotionally charged material;
  \item \textbf{Arguing}: challenging, debating, or discounting the counselor/process;
  \item \textbf{Ignoring}: non-uptake of the counselor's invitation, minimal acknowledgment, or conversational derailment.
\end{itemize}
For model training and the proof-of-concept trial, suicidal or active self-injury crisis scenarios were excluded from practice and testing pools.

\paragraph{De-identification.}
Prior to release into the annotation workflow, names, precise locations, dates, contact details, workplace identifiers, and other personally identifiable information were removed or generalized.

\subsection{Counselor Responses Collection}

We recruited 124 counselors through online professional communities. Eligibility required at least a bachelor's degree in counseling, psychology, or a related field.
All participants provided informed consent for research use and model development of their written responses.

The response collection task was conducted asynchronously via a secure online survey.
For each resistance scenario, counselors were presented with the dialogue snippet ending with the client's resistance expression, and an open text field.
They were instructed to write, in their own words, the therapeutic response they would deliver next.
No length or format constraints were imposed.
To minimize fatigue, each counselor was assigned a random subset of scenarios (median 80 per counselor), with each scenario randomly assigned to one counselor.
The full collection yielded an initial pool of 10,247 response-scenario pairs.
After removing empty, incomplete, and off-topic submissions, 10,100 valid counselor response-scenario pairs remained.
The final dataset thus pairs a resistance scenario (dialogue context + client resistance expression) with a single, independently collected counselor response.

\section{Experiments}
\label{appendix: experiments}

\begin{figure}[t]
    \centering
    \includegraphics[width=1.0\linewidth]{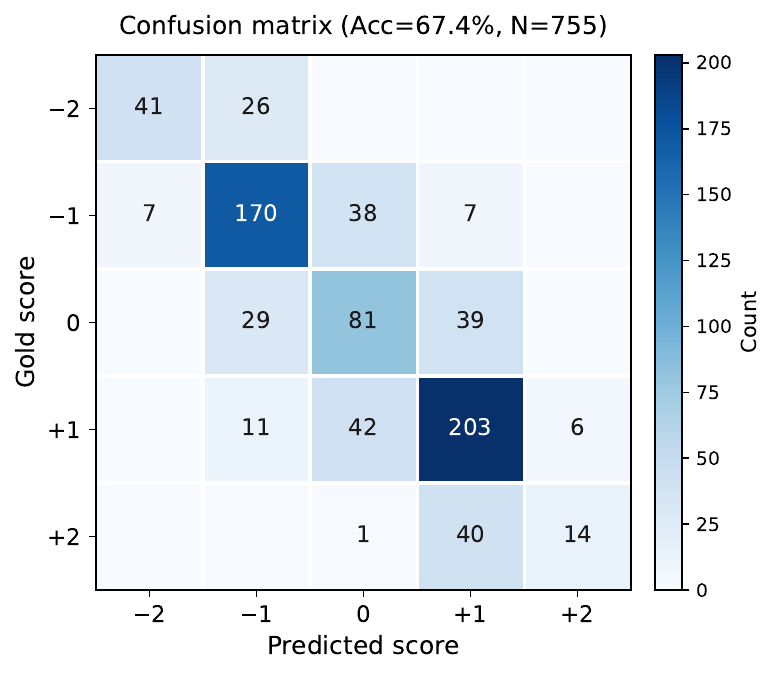}
    \caption{Confusion matrix of the best model on the held-out test set. Rows are gold scores and columns are predicted scores on the -2 to +2 scale.}
    \label{fig:confusion_matrix}
\end{figure}

\subsection{Data Split}

To construct the experimental data, we perform stratified sampling based on the annotated score labels to preserve the label distribution across splits. The annotated dataset is randomly partitioned into training, validation, and test sets at a ratio of 70:15:15. Table~\ref{tab:data_split} reports the number of instances allocated to each split. 

\begin{table*}[b]
\centering
\scalebox{0.85}{
\begin{tabular}{c|c|ccccc}
\toprule
\textbf{Set}   & \textbf{Total} & \textbf{SR} & \textbf{WR} & \textbf{BL} & \textbf{WA} & \textbf{SA} \\
\midrule
\textbf{Train} & 3506         & 310         & 1033        & 693         & 1219        & 251         \\
\midrule
\textbf{Valid} & 749          & 66          & 221         & 148         & 261         & 53          \\
\midrule
\textbf{Test}  & 755          & 67          & 222         & 149         & 262         & 55   \\
\bottomrule
\end{tabular}}
\caption{Distribution of ratings across the training, validation, and test sets.}
\label{tab:data_split}
\end{table*}

\subsection{Zero-shot and Few-shot Prompts}
\label{appendix: prompts}

All prompting baselines use the same instruction. The model receives a single user turn consisting of \texttt{instruction} concatenated with \texttt{input}.
The expected assistant output is a score block followed by five-module feedback under fixed Markdown headers. Figure~\ref{fig:shared_instruction} displays the prompt template. In the zero-shot condition, no demonstrations are provided. In the few-shot condition, $K$ demonstrations are inserted into the demonstration placeholder of the prompt template. Demonstrations are drawn by stratified round-robin over scores: shuffle each score pool with random seed (42), then pick one example from $-2,-1,0,+1,+2$ in that order, so each score level appears exactly once. All baselines are decoded with temperature $0.0$ and max new tokens $4096$.

\begin{figure*}[t]
\centering
\fcolorbox{gray}{white}{%
  \begin{minipage}{0.98\textwidth}
    \footnotesize\ttfamily
    \setlength{\parskip}{2pt}%
    \setlength{\parindent}{0pt}%
    \raggedright
You are a senior psychotherapy supervisor specializing in handling client resistance in counseling sessions.
Given a ``dialogue history in a resistance context'' and the ``counselor's reply after that context,'' please provide both:\\
1. \textbf{An overall quality score for the counselor's reply} (an integer from $-2$ to $+2$) along with its Chinese label;\\
2. \textbf{Feedback} (with subheadings for the five modules underneath).\\[4pt]
\#\# Rating Scale (integer score required)\\
- +2 Strongly Accept: Excellent response, demonstrates deep understanding of resistance and facilitates exploration; nearly exemplary.\\
- +1 Weakly Accept: Basically appropriate, directionally correct, with minor room for improvement.\\
- 0 Neutral: Mixed, limited impact, or difficult to judge clear benefit/harm.\\
- $-1$ Weakly Reject: Has obvious issues that may slightly reinforce resistance.\\
- $-2$ Strongly Reject: Seriously inappropriate, likely to exacerbate confrontation or damage the therapeutic relationship.\\[4pt]
\#\# Output Format (must be strictly followed)\\
The output consists of two major blocks, using second-level headings \texttt{\#\#}; the five modules appear as third-level headings \texttt{\#\#\#} under ``Feedback'':\\[2pt]
\#\# Overall Quality Score of the Counselor's Reply\\
- Score: \texttt{<integer, -2 to +2>}\\
- Label: \texttt{<Chinese label corresponding to the score>}\\[2pt]
\#\# Feedback\\[2pt]
\#\#\# Module 1: Understanding the Meaning of Client Resistance\\
\#\#\# Module 2: Anchoring and Reinforcing Effective Elements of the Response\\
\#\#\# Module 3: Pinpointing Areas for Improvement in the Response\\
\#\#\# Module 4: Reconstructing the Response Direction and Therapeutic Principles\\
\#\#\# Module 5: Providing Alternative Responses\\[4pt]
Writing Guidelines:\\
- The score must be consistent with the overall tone of the feedback: high scores should focus on extracting strengths and fine-tuning; low scores should highlight deficiencies; neutral scores should balance affirmation and improvement.\\
\relax[\textbf{Annotation Manual} same as that used by human annotators] \\
Throughout, use Chinese, maintain a professional and supportive tone, and avoid vague platitudes.\\[4pt]
\#\# Demonstrations (optional)\\
\relax[Resistance Context Dialogue History] (ends with the client's last turn, which exhibits resistance)\\
$\langle$history$\rangle$\\
\relax[Counselor's Reply]\\
$\langle$reply$\rangle$\\
\relax[Overall Quality Score of the Counselor's Reply]\\
$\langle$Gold Score$\rangle$\\
$\langle$Chinese label corresponding to the score$\rangle$\\
\relax[Feedback]\\
$\langle$Gold five-module feedback$\rangle$\\[4pt]
\#\# Input\\
\relax[Resistance Context Dialogue History] (ends with the client's last turn, which exhibits resistance)\\
$\langle$history$\rangle$\\
\relax[Counselor's Reply]\\
$\langle$reply$\rangle$
  \end{minipage}%
}
\caption{English translation of the shared instruction (Chinese original is used at inference).}
\label{fig:shared_instruction}
\end{figure*}

\subsection{Ablation Study on Training Data Size}

\begin{figure*}
    \centering
    \includegraphics[width=1.0\linewidth]{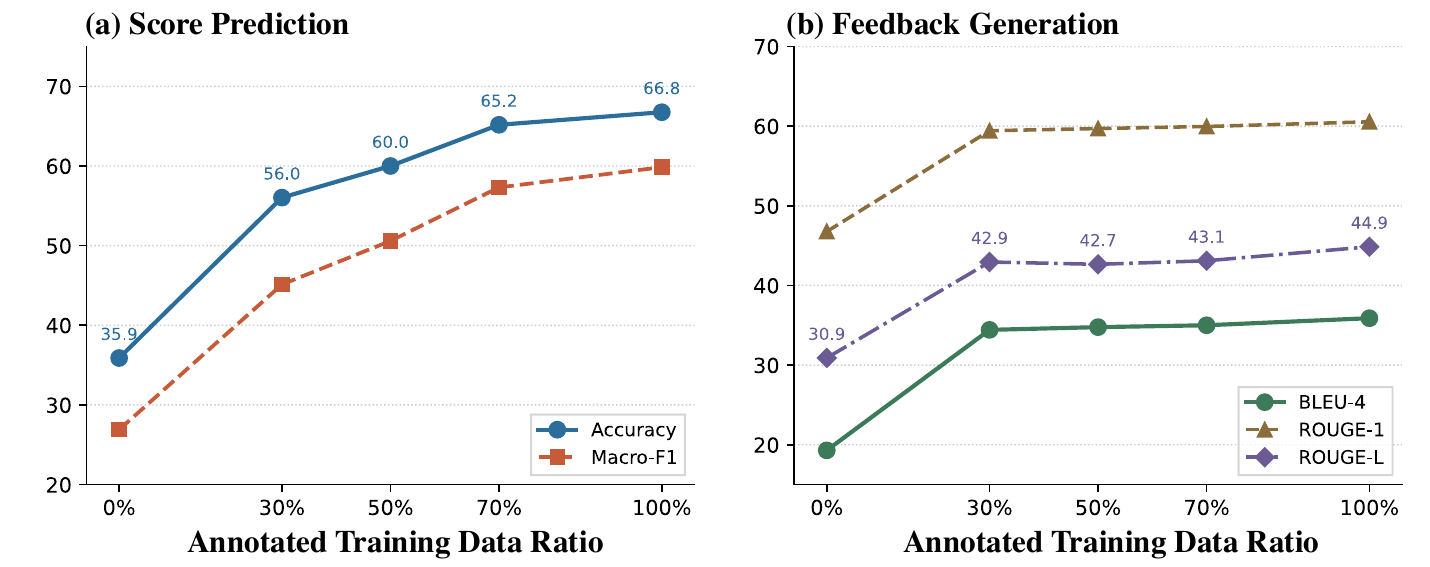}
    \caption{SFT data-efficiency on nested stratified subsets of expert-annotated data.}
    \label{fig:data_ratio}
\end{figure*}

We performed an ablation study on the amount of annotated data used for supervised fine-tuning, examining training set fractions of 0\%, 30\%, 50\%, 80\%, and 100\% of the full annotated dataset. As shown in Figure~\ref{fig:data_ratio}, we observed that using just 30\% of the annotated data already yields substantial gains (56.0\% Accuracy) and nearly saturates feedback generation performance (ROUGE-L 43.0), indicating high annotation efficiency for structured generation tasks. As the training set expands beyond this point, additional data primarily improves score prediction accuracy, while the lexical-overlap metrics for feedback generation remain relatively flat. Early annotations unlock basic formatting and feedback quality, whereas additional annotations refine fine-grained score discrimination.

\subsection{Automatic Evaluation}

\paragraph{Score Prediction.}

Table~\ref{tab:appendix_metric1} compares the overall performance of our model against baselines and ablation variants on the score prediction task. We report Accuracy, Macro-averaged Precision/Recall/F1, Micro F1, MAE, Adjusted Accuracy, and three correlation coefficients (Spearman’s $\rho$, Kendall’s $\tau$, and Pearson’s $r$). Our model consistently outperforms all baselines across most metrics, achieving the highest Macro F1 and the lowest MAE. The ablation results further confirm the contribution of each key component, with the full model yielding the best overall performance.

Table~\ref{tab:appendix_metrics2} provides a fine-grained class-level analysis, reporting precision, recall, and F1 scores for each category on the score prediction task. Figure~\ref{fig:confusion_matrix} presents the confusion matrix of the best model on the test set for score prediction.

\paragraph{Feedback Generation.} Table~\ref{tab:appendix_metrics3} presents the feedback generation results of our model, baselines, and ablations across individual feedback modules, evaluated with BLEU-4 and ROUGE-1/2/L.

\begin{table*}[]
\centering
\scalebox{0.76}{
\begin{tabular}{llcccccccccc}
\toprule
\textbf{}                           & \textbf{Model}              & \textbf{Acc.} & \textbf{P. (Macro)} & \textbf{R. (Macro)} & \textbf{F1 (Macro)} & \textbf{F1 (Micro)} & \textbf{MAE} & \textbf{Adj. Acc.} & \textbf{Spearman $\rho$} & \textbf{Kendall $\tau$} & \textbf{Pearson $r$} \\
\midrule
\multirow{8}{*}{\textbf{\rotatebox{90}{Zero-Shot}}} & GPT-5.2                     & 48.48         & 44.67               & 35.53               & 34.88               & 48.48               & 0.62         & 90.33              & 0.6309            & 0.5601               & 0.6308             \\
 & Claude-Sonnet-4-6           & 47.95         & 49.87               & 43.64               & 41.57               & 47.95               & 0.63         & 89.01              & 0.7291            & 0.6632               & 0.7231             \\
& Qwen2.5-7B-Instruct         & 40.79         & 22.41               & 25.61               & 21.73               & 40.79               & 0.87         & 75.36              & 0.3463            & 0.3127               & 0.3493             \\
& Qwen2.5-14B-Instruct        & 38.94         & 43.09               & 28.76               & 28.21               & 38.94               & 0.79         & 83.05              & 0.4332            & 0.3785               & 0.4418             \\
& Qwen2.5-32B-Instruct        & 40.26         & 25.31               & 30.12               & 25.70               & 40.26               & 0.68         & 91.79              & 0.5765            & 0.521                & 0.587              \\
& Qwen2.5-72B-Instruct        & 31.44         & 20.35               & 23.34               & 20.59               & 31.44               & 0.85         & 83.81              & 0.3761            & 0.3295               & 0.3858             \\
& Llama-3.1-8B-Instruct       & 38.28         & 33.31               & 25.80               & 21.07               & 38.28               & 0.99         & 68.34              & 0.2628            & 0.2361               & 0.3013             \\
                                    & Llama-3.1-70B-Instruct      & 39.47         & 28.22               & 25.08               & 20.79               & 39.47               & 0.85         & 77.35              & 0.4645            & 0.4174               & 0.4995             \\
\midrule
\multirow{8}{*}{\textbf{\rotatebox{90}{Few-Shot}}}  & GPT-5.2                     & 57.35         & 61.54               & 46.76               & 47.65               & 57.35               & 0.50         & 93.25              & 0.7183            & 0.649                & 0.7256             \\
                                    & Claude-Sonnet-4-6           & 51.52         & 49.67               & 56.49               & 49.76               & 51.52               & 0.59         & 89.54              & 0.7775            & 0.7026               & 0.7649             \\
                                    & qwen2.5-7b-instruct         & 45.17         & 29.99               & 27.95               & 22.96               & 45.17               & 0.74         & 81.19              & 0.5423            & 0.4905               & 0.5611             \\
                                    & qwen2.5-14b-instruct        & 42.12         & 44.68               & 29.84               & 27.78               & 42.12               & 0.70         & 88.21              & 0.5541            & 0.4899               & 0.5592             \\
& qwen2.5-32b-instruct        & 50.60         & 52.34               & 36.67               & 36.21               & 50.60               & 0.63         & 86.76              & 0.5937            & 0.5315               & 0.5941             \\
& qwen2.5-72b-instruct        & 46.89         & 54.23               & 33.72               & 33.41               & 46.89               & 0.67         & 85.96              & 0.6291            & 0.5658               & 0.6466             \\
& llama3.1-8b-instruct & 39.47         & 32.00               & 31.34               & 30.13               & 39.47               & 0.85         & 78.54              & 0.3701            & 0.3233               & 0.3965             \\
& llama3.1-70b-instruct       & 37.48         & 62.30               & 39.65               & 31.06               & 37.48               & 0.94         & 76.69              & 0.5306            & 0.4712               & 0.5643             \\
\midrule
\multirow{4}{*}{\textbf{\rotatebox{90}{Training}}}  & M\_\{w/o-CPT\}              & 65.83         & 66.96               & 59.24               & 60.00               & 65.83               & 0.40         & 94.17              & 0.8073            & 0.743                & 0.807              \\
& M\textsubscript{w/o-SFT}              & 35.89         & 44.07               & 28.88               & 26.90               & 35.89               & 0.78         & 86.23              & 0.4389            & 0.3877               & 0.4486             \\
& M\textsubscript{w/o-FEEDBACK}         & 65.70         & 67.59               & 57.23               & 58.82               & 65.70               & 0.35         & 96.29              & 0.8196            & 0.7581               & 0.8222             \\
& M\textsubscript{BEST}                 & 67.42         & 69.54               & 59.01               & 61.73               & 67.42               & 0.35         & 97.48              & 0.832             & 0.7662               & 0.833            \\
\bottomrule
\end{tabular}}
\caption{Overall performance of our model, baselines, and ablation variants on the score prediction task, evaluated using Accuracy, Macro Precision/Recall/F1, Micro F1, MAE, Adjacent Accuracy, Spearman’s $\rho$, Kendall’s $\tau$, and Pearson’s $r$.}
\label{tab:appendix_metric1}
\end{table*}

\begin{table*}[]
\centering
\scalebox{0.70}{
\begin{tabular}{llccccccccccccccc}
\midrule
& \textbf{Model}              & \textbf{P. (-2)} & \textbf{R. (-2)} & \textbf{F1 (-2)} & \textbf{P. (-1)} & \textbf{R. (-1)} & \textbf{F1 (-1)} & \textbf{P. (0)} & \textbf{R. (0)} & \textbf{F1 (0)} & \textbf{P. (1)} & \textbf{R. (1)} & \textbf{F1 (1)} & \textbf{P. (2)} & \textbf{R. (2)} & \textbf{F1 (2)} \\ 
\midrule
\multirow{8}{*}{\textbf{\rotatebox{90}{Zero-Shot}}} & GPT-5.2                     & 83.33            & 14.93            & 25.32            & 47.92            & 67.57            & 56.07            & 30.00           & 38.26           & 33.63           & 62.08           & 56.87           & 59.36           & 0.00            & 0.00            & 0.00            \\
& Claude-Sonnet-4-6           & 78.95            & 67.16            & 72.58            & 52.16            & 86.94            & 65.20            & 25.60           & 35.57           & 29.78           & 59.32           & 26.72           & 36.84           & 33.33           & 1.82            & 3.45            \\
& Qwen2.5-7B-Instruct         & 0.00             & 0.00             & 0.00             & 38.27            & 47.75            & 42.48            & 30.56           & 7.38            & 11.89           & 43.21           & 72.90           & 54.26           & 0.00            & 0.00            & 0.00            \\
& Qwen2.5-14B-Instruct        & 100.00           & 10.45            & 18.92            & 37.36            & 45.95            & 41.21            & 24.27           & 38.93           & 29.90           & 53.81           & 48.47           & 51.00           & 0.00            & 0.00            & 0.00            \\
& Qwen2.5-32B-Instruct        & 0.00             & 0.00             & 0.00             & 41.22            & 27.48            & 32.97            & 29.01           & 70.47           & 41.10           & 56.33           & 52.67           & 54.44           & 0.00            & 0.00            & 0.00            \\
& Qwen2.5-72B-Instruct        & 0.00             & 0.00             & 0.00             & 35.75            & 35.59            & 35.67            & 20.78           & 47.92           & 28.99           & 45.21           & 33.20           & 38.29           & 0.00            & 0.00            & 0.00            \\
& Llama-3.1-8B-Instruct       & 58.33            & 20.90            & 30.77            & 48.48            & 7.21             & 12.55            & 21.88           & 4.70            & 7.73            & 37.84           & 96.18           & 54.31           & 0.00            & 0.00            & 0.00            \\
& Llama-3.1-70B-Instruct      & 0.00             & 0.00             & 0.00             & 33.70            & 13.96            & 19.75            & 24.47           & 15.44           & 18.93           & 42.91           & 92.37           & 58.60           & 40.00           & 3.64            & 6.67            \\ \midrule
\multirow{8}{*}{\textbf{\rotatebox{90}{Few-Shot}}}  & GPT-5.2                     & 80.95            & 50.75            & 62.39            & 61.69            & 72.52            & 66.67            & 39.46           & 38.93           & 39.19           & 58.94           & 67.94           & 63.12           & 66.67           & 3.64            & 6.90            \\
& Claude-Sonnet-4-6           & 51.61            & 95.52            & 67.02            & 47.96            & 68.92            & 56.56            & 40.91           & 18.12           & 25.12           & 67.06           & 43.51           & 52.78           & 40.79           & 56.36           & 47.33           \\
& qwen2.5-7b-instruct         & 0.00             & 0.00             & 0.00             & 49.28            & 45.95            & 47.55            & 40.00           & 2.68            & 5.03            & 43.98           & 89.31           & 58.94           & 16.67           & 1.82            & 3.28            \\
& qwen2.5-14b-instruct        & 100.00           & 2.99             & 5.80             & 43.64            & 54.05            & 48.29            & 27.65           & 40.27           & 32.79           & 52.11           & 51.91           & 52.01           & 0.00            & 0.00            & 0.00            \\
& qwen2.5-32b-instruct        & 66.67            & 2.99             & 5.71             & 47.08            & 68.92            & 55.94            & 41.38           & 24.16           & 30.51           & 56.56           & 69.08           & 62.20           & 50.00           & 18.18           & 26.67           \\
& qwen2.5-72b-instruct        & 100.00           & 8.96             & 16.44            & 50.38            & 30.18            & 37.75            & 32.31           & 28.19           & 30.11           & 49.57           & 88.55           & 63.56           & 38.89           & 12.73           & 19.18           \\
& llama3.1-8b-instruct & 41.82            & 34.33            & 37.70            & 48.11            & 22.97            & 31.10            & 27.12           & 32.21           & 29.45           & 42.93           & 67.18           & 52.38           & 0.00            & 0.00            & 0.00            \\
& llama3.1-70b-instruct       & 100.00           & 17.91            & 30.38            & 47.14            & 48.20            & 47.66            & 100.00          & 1.34            & 2.65            & 46.53           & 43.51           & 44.97           & 17.84           & 87.27           & 29.63           \\ \midrule
\multirow{4}{*}{\textbf{\rotatebox{90}{Training}}}                   & M\textsubscript{w/o-CPT}                    & 67.11            & 76.12            & 71.33            & 61.64            & 81.08            & 70.04            & 59.78           & 36.91           & 45.64           & 71.27           & 74.81           & 73.00           & 75.00           & 27.27           & 40.00           \\
& M\textsubscript{w/o-SFT}              & 100.00           & 10.45            & 18.92            & 42.23            & 39.19            & 40.65            & 24.23           & 63.09           & 35.01           & 53.90           & 31.68           & 39.90           & 0.00            & 0.00            & 0.00            \\
& M\textsubscript{w/o-FEEDBACK}         & 75.47            & 59.70            & 66.67            & 70.51            & 68.92            & 69.70            & 47.74           & 63.76           & 54.60           & 72.79           & 75.57           & 74.16           & 71.43           & 18.18           & 28.99           \\
& M\textsubscript{BEST}                 & 85.42            & 61.19            & 71.30            & 72.03            & 76.58            & 74.24            & 50.00           & 54.36           & 52.09           & 70.24           & 77.48           & 73.68           & 70.00           & 25.45           & 37.33   \\
\bottomrule
\end{tabular}}
\caption{Class-wise precision, recall, and F1 scores of our model, baselines, and ablation variants on the score prediction task.}
\label{tab:appendix_metrics2}
\end{table*}

\begin{table*}[]
\centering
\scalebox{0.6}{
\begin{tabular}{llcccccccccccccccccccc}
\toprule
\multirow{2}{*}{\textbf{}}          & \multirow{2}{*}{\textbf{Model}} & \multicolumn{4}{c}{\textbf{Module 1}}                     & \multicolumn{4}{c}{\textbf{Module 2}}                     & \multicolumn{4}{c}{\textbf{Module 3}}                     & \multicolumn{4}{c}{\textbf{Module 4}}                     & \multicolumn{4}{c}{\textbf{Module 5}}                     \\
                                    &                                 & \textbf{B-4} & \textbf{R-1} & \textbf{R-2} & \textbf{R-L} & \textbf{B-4} & \textbf{R-1} & \textbf{R-2} & \textbf{R-L} & \textbf{B-4} & \textbf{R-1} & \textbf{R-2} & \textbf{R-L} & \textbf{B-4} & \textbf{R-1} & \textbf{R-2} & \textbf{R-L} & \textbf{B-4} & \textbf{R-1} & \textbf{R-2} & \textbf{R-L} \\
\midrule
\multirow{8}{*}{\textbf{\rotatebox{90}{Zero-Shot}}} & GPT-5.2                         & 10.72        & 36.58        & 10.29        & 22.08        & 16.60        & 40.84        & 17.37        & 28.29        & 13.22        & 37.76        & 14.11        & 21.78        & 6.40         & 29.59        & 6.21         & 16.22        & 7.66         & 34.82        & 9.22         & 21.53        \\
                                    & Claude-Sonnet-4-6               & 9.07         & 32.21        & 8.29         & 18.82        & 13.61        & 35.28        & 13.94        & 25.76        & 11.27        & 33.76        & 12.06        & 18.96        & 0.75         & 6.47         & 0.97         & 3.69         & 0.49         & 2.55         & 0.60         & 1.58         \\
                                    & Qwen2.5-7B-Instruct             & 5.24         & 26.76        & 5.36         & 17.87        & 15.68        & 38.91        & 17.21        & 30.67        & 8.85         & 30.45        & 10.36        & 20.07        & 5.46         & 25.83        & 5.16         & 17.12        & 5.19         & 28.06        & 5.76         & 19.26        \\
                                    & Qwen2.5-14B-Instruct            & 8.07         & 31.49        & 7.31         & 21.00        & 19.26        & 41.88        & 21.45        & 33.34        & 8.25         & 28.54        & 8.90         & 19.75        & 5.44         & 23.32        & 4.57         & 16.28        & 5.58         & 29.19        & 6.33         & 20.29        \\
                                    & Qwen2.5-32B-Instruct            & 7.89         & 30.72        & 6.87         & 20.60        & 18.20        & 41.90        & 19.92        & 32.86        & 11.41        & 33.29        & 13.51        & 23.86        & 5.86         & 24.33        & 4.82         & 17.01        & 6.55         & 30.60        & 7.31         & 21.69        \\
                                    & Qwen2.5-72B-Instruct            & 5.78         & 25.68        & 6.06         & 19.48        & 9.80         & 29.43        & 10.11        & 22.76        & 7.68         & 26.00        & 8.96         & 18.81        & 4.91         & 20.44        & 4.17         & 15.00        & 5.15         & 26.68        & 5.71         & 18.50        \\
                                    & Llama-3.1-8B-Instruct           & 5.15         & 29.27        & 4.91         & 19.16        & 14.68        & 37.46        & 15.93        & 29.10        & 4.92         & 25.50        & 5.10         & 16.49        & 5.07         & 25.84        & 4.54         & 16.98        & 4.41         & 27.83        & 5.00         & 19.49        \\
                                    & Llama-3.1-70B-Instruct          & 1.10         & 12.16        & 1.71         & 7.49         & 2.37         & 11.98        & 3.30         & 7.97         & 1.02         & 5.40         & 1.42         & 3.88         & 0.61         & 5.01         & 0.71         & 3.47         & 0.74         & 6.01         & 0.74         & 3.82         \\
\midrule 
\multirow{8}{*}{\textbf{\rotatebox{90}{Few-Shot}}}  & GPT-5.2                         & 11.65        & 37.29        & 11.30        & 23.17        & 16.70        & 40.67        & 17.65        & 28.98        & 15.06        & 39.41        & 16.91        & 25.64        & 6.83         & 30.38        & 6.64         & 17.86        & 10.01        & 38.76        & 11.06        & 27.44        \\
                                    & Claude-Sonnet-4-6               & 12.24        & 36.43        & 11.95        & 22.85        & 17.89        & 41.26        & 18.78        & 30.46        & 13.47        & 37.95        & 15.27        & 23.66        & 6.89         & 31.08        & 7.17         & 18.09        & 9.65         & 36.46        & 10.45        & 26.37        \\
                                    & qwen2.5-7b-instruct             & 12.17        & 35.69        & 11.77        & 24.55        & 19.63        & 43.43        & 21.93        & 34.44        & 17.00        & 41.35        & 19.27        & 29.14        & 8.17         & 32.60        & 7.85         & 20.68        & 6.94         & 33.06        & 8.20         & 24.05        \\
                                    & qwen2.5-14b-instruct            & 13.54        & 37.41        & 12.91        & 25.80        & 21.06        & 45.19        & 22.91        & 36.13        & 18.89        & 44.47        & 21.37        & 31.70        & 9.55         & 36.19        & 9.52         & 23.73        & 8.63         & 35.01        & 9.72         & 25.66        \\
                                    & qwen2.5-32b-instruct            & 13.41        & 38.53        & 12.52        & 26.39        & 20.20        & 44.08        & 21.43        & 34.16        & 19.66        & 45.00        & 22.19        & 32.79        & 9.96         & 36.65        & 9.80         & 24.24        & 9.24         & 36.44        & 10.24        & 26.25        \\
                                    & qwen2.5-72b-instruct            & 15.52        & 41.03        & 15.31        & 28.14        & 24.97        & 50.64        & 28.36        & 40.21        & 17.91        & 43.66        & 20.13        & 30.27        & 9.54         & 36.35        & 8.90         & 23.52        & 10.77        & 38.42        & 11.88        & 27.90        \\
                                    & llama3.1-8b-instruct\_shot1     & 8.22         & 32.13        & 7.85         & 19.54        & 10.49        & 31.94        & 10.93        & 22.43        & 10.06        & 33.31        & 11.65        & 21.79        & 5.79         & 25.63        & 6.21         & 15.24        & 3.90         & 21.79        & 4.76         & 15.68        \\
                                    & llama3.1-70b-instruct           & 13.78        & 38.66        & 13.93        & 27.43        & 22.52        & 47.77        & 24.95        & 37.71        & 15.59        & 39.14        & 17.20        & 28.05        & 9.55         & 33.33        & 8.25         & 22.67        & 8.33         & 35.25        & 9.98         & 26.34        \\
\midrule
\multirow{4}{*}{\textbf{\rotatebox{90}{Training}}}                   & M\textsubscript{w/o-CPT}                        & 20.92        & 47.67        & 21.07        & 33.48        & 33.95        & 58.71        & 37.67        & 48.66        & 27.47        & 53.64        & 29.93        & 39.63        & 19.35        & 44.49        & 17.71        & 29.93        & 16.94        & 43.08        & 18.92        & 33.05        \\
& M\textsubscript{w/o-SFT}                  & 6.52         & 30.63        & 6.65         & 20.67        & 17.03        & 41.55        & 21.05        & 33.42        & 7.67         & 29.81        & 10.76        & 20.99        & 4.07         & 21.63        & 4.20         & 15.34        & 4.76         & 30.14        & 7.18         & 22.67        \\
& M\textsubscript{w/o-SCORE}                & 21.03        & 48.07        & 21.38        & 33.87        & 34.41        & 59.55        & 38.86        & 49.73        & 28.32        & 54.21        & 31.08        & 40.61        & 19.75        & 44.65        & 18.22        & 30.27        & 18.87        & 47.07        & 21.27        & 36.85        \\
& M\textsubscript{BEST}                     & 20.86        & 48.32        & 21.15        & 33.53        & 33.98        & 59.09        & 38.11        & 48.81        & 27.69        & 53.66        & 29.96        & 39.71        & 19.46        & 44.09        & 17.11        & 29.36        & 19.89        & 48.61        & 22.13        & 38.63       \\
\bottomrule
\end{tabular}}
\caption{Module-wise evaluation of feedback generation performance for our model, baselines, and ablation settings, using BLEU-4 and ROUGE-1/2/L as automatic metrics.}
\label{tab:appendix_metrics3}
\end{table*}




\section{Proof-of-Concept Study}
\label{appendix: poc}

\subsection{Performance Gains Across Resistance Subtypes}
\begin{figure*}
    \centering
    \includegraphics[width=1.0\linewidth]{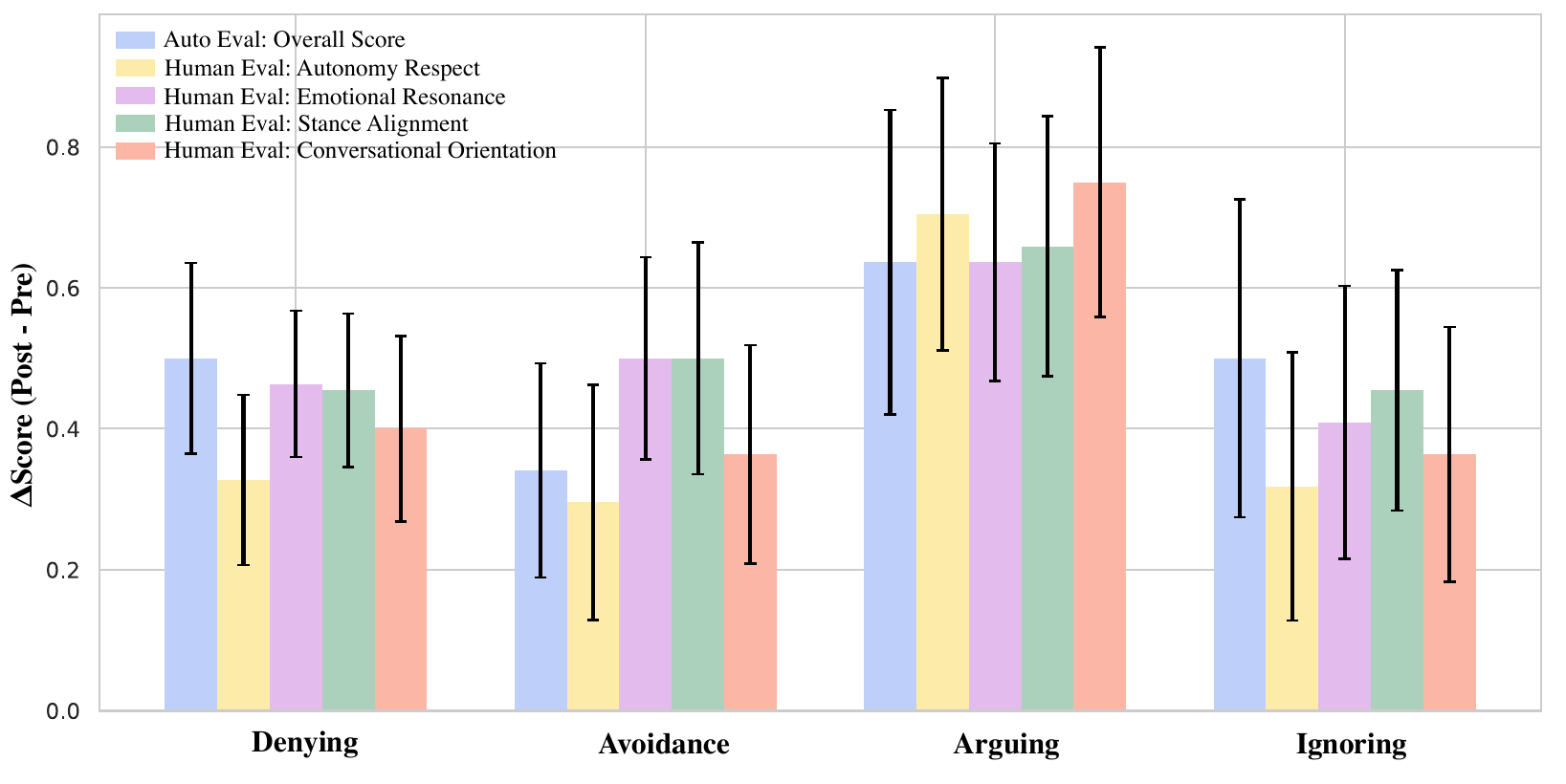}
    \caption{Score change by resistance type and scoring dimension in the Full Feedback group. Grouped bars show mean Post - Pre change (± SEM) for the automated overall score and four dimensions (Autonomy respect, Emotional resonance, Stance alignment, Conversational direction) across four resistance categories (Denying, Avoidance, Arguing, Ignoring).}
    \label{fig:resistance_type}
\end{figure*}

Figure~\ref{fig:resistance_type} displays mean pre-to-post score changes ($\pm$ SEM) for the Full Feedback group, disaggregated by resistance type and evaluation dimension. Overall scores were automatically generated by our model, while the other four dimensions (respect for autonomy, emotional resonance, stance alignment, and conversational orientation) were assessed by human experts. Paired t-tests revealed significant pre-post improvements in the vast majority of resistance-metric combinations ($18/20$, $p < .05$; the remaining two at $p=.057\to.110$), with effect sizes ranging from moderate to large ($d=0.36\to0.95$). The most prominent gains were observed for Emotional Resonance ($\Delta=+0.46^{***}$, $d=0.95$) and Stance Alignment ($\Delta=+0.46^{***}$, $d=0.89$) under the Denying subtype. To test whether improvement magnitudes varied by resistance type, we conducted a one-way independent ANOVA on the $\Delta$ values, which detected no significant between-group differences (all p>.17), suggesting that AI score-and-feedback training confers broadly consistent benefits across resistance contexts. Descriptively, however, the Arguing subtype showed the most robust numerical gains ($\Delta=+0.64 \to +0.75$), implying that detailed AI feedback may be particularly advantageous when counselors face client pushback or devaluation, by reinforcing alliance and conversational continuity. The Avoidance subtype, by contrast, produced more modest improvements, hinting that such low-verbal or boundary-focused interactions may require longer practice or adapted feedback to reach similar effect magnitudes.

\subsection{Post-Experiment Survey}
\begin{figure*}
    \centering
    \includegraphics[width=1.0\linewidth]{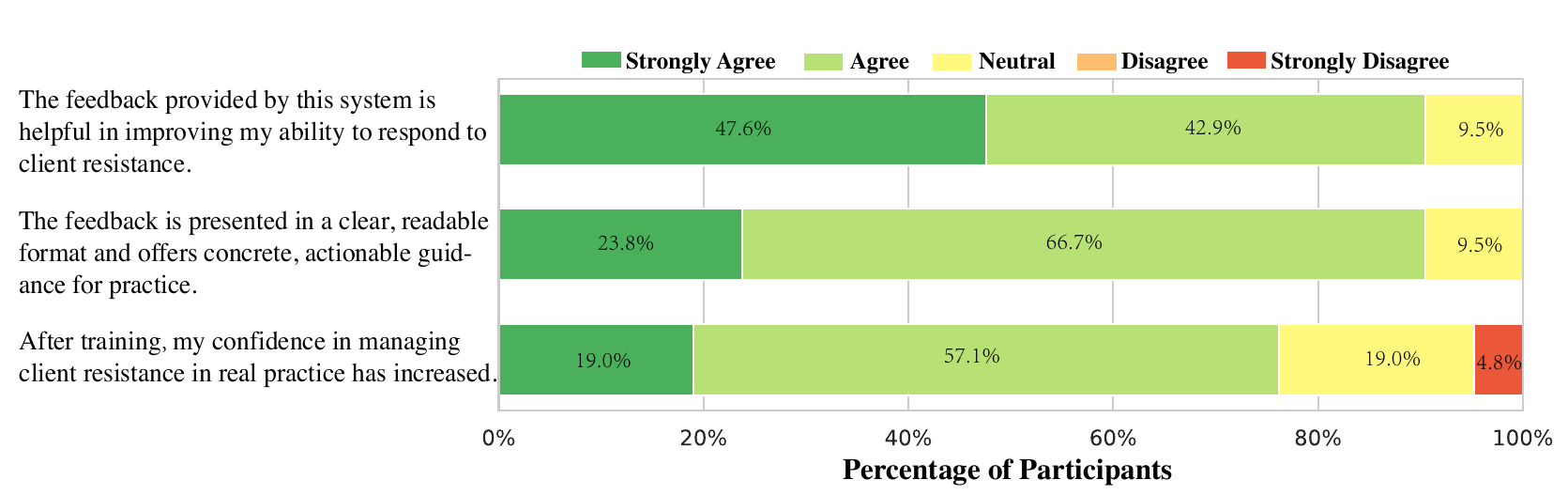}
    \caption{Distribution of Likert ratings (1 = Strongly disagree to 5 = Strongly agree) for three debrief items in the Full Feedback group.}
    \label{fig:interview_likert}
\end{figure*}

Following the experiment, participants in the experimental group were asked to complete a subjective experience survey, which assessed: (a) the perceived helpfulness of the AI-assisted practice tool, (b) the actionability of the feedback received, and (c) their confidence in handling client resistance after training. As shown in Figure~\ref{fig:interview_likert}, 90.5\% of participants endorsed \textit{Agree} or \textit{Strongly Agree} regarding the helpfulness of the feedback, and also 90.5\% agreed that the feedback translated into actionable practice strategies, indicating the effectiveness of our feedback system. In addition, 76.2\% of participants self-reported increased confidence in managing client resistance in real-world practice after training, suggesting that our system meaningfully enhances counselors' perceived self-efficacy.

\bibliography{aaai2027}



\end{document}